\documentclass[11pt]{article}

\usepackage[preprint]{acl}

\usepackage{times}
\usepackage{latexsym}

\usepackage[T1]{fontenc}

\usepackage[utf8]{inputenc}

\usepackage{microtype}

\usepackage{inconsolata}

\usepackage{graphicx}
\usepackage{booktabs}
\usepackage{colortbl}
\usepackage{amsmath}
\usepackage{amssymb}
\usepackage{placeins}
\usepackage{fvextra}
\usepackage{multirow}
\usepackage{dblfloatfix}
\usepackage{algorithmicx}
\usepackage{algpseudocode}
\definecolor{DTBlue}{HTML}{E8F2FA}

\title{DecoTrace: Reducing Topology Traces in LLM Multi-Agent Systems}

\author{
  Junhui Chen\textsuperscript{1}\qquad
  Yu Zhang\textsuperscript{1}\qquad
  Lantian Li\textsuperscript{1}\thanks{Corresponding author. \texttt{lilt@bupt.edu.cn}}\qquad
  Dong Wang\textsuperscript{2}\\
  {\normalfont\textsuperscript{1}School of Artificial Intelligence, Beijing University of Posts and Telecommunications, China}\\
  {\normalfont\textsuperscript{2}Center for Speech and Language Technologies, BNRist, Tsinghua University, China}
}

\begin{document}
\maketitle
\begin{abstract}
Execution traces from LLM multi-agent systems can reveal hidden communication topologies. We introduce \textsc{DecoTrace}, a training-free protocol that reduces source, path, and order traces without modifying the collaboration graph. In one model call, each worker produces role-specific local work, a successor state, and a final contribution. \textsc{DecoTrace} merges incoming states without sender labels, replaces propagated states rather than appending message histories, and randomly permutes final contributions to decouple presentation order from execution order. This weakens inference based on correlations among intermediate outputs and sender cues in received messages. We evaluate CIA and WebWeaver on MMLU, GSM8K, SVAMP, and HumanEval across models and topologies. For CIA, we compare reasoning outputs extracted from the unprotected system's public responses with anonymous worker contributions supplied directly to the attacker under \textsc{DecoTrace}; AUC decreases by 11.8--31.4 percentage points. For WebWeaver, which observes messages received by a compromised worker, we adapt its decoding to merged states; local source-recovery F1 decreases by 10.3--51.0 percentage points and global graph-recovery F1 by 2.2--17.9 percentage points. A task-adapted variant also maintains distributed question-answering performance on HotpotQA. The results support reducing topology leakage by controlling communication content and release order.
\end{abstract}

\section{Introduction}

Large language model (LLM) agents increasingly collaborate through specialized roles and exchanges of intermediate results \citep{li2023camel,hong2024metagpt,qian2024chatdev}. Their communication graph determines what information each worker receives and how its computation depends on other workers. Recent systems optimize this topology alongside agent roles, task performance, and computational cost \citep{zhuge2024gptswarm,zhang2025gdesigner,boyi2025adaptive,li2026assemble}. By encoding task decomposition and routing decisions, the graph reflects the resources invested in system design and constitutes a valuable system asset.

\begin{figure*}[t]
  \centering
  \includegraphics[width=0.93\textwidth]{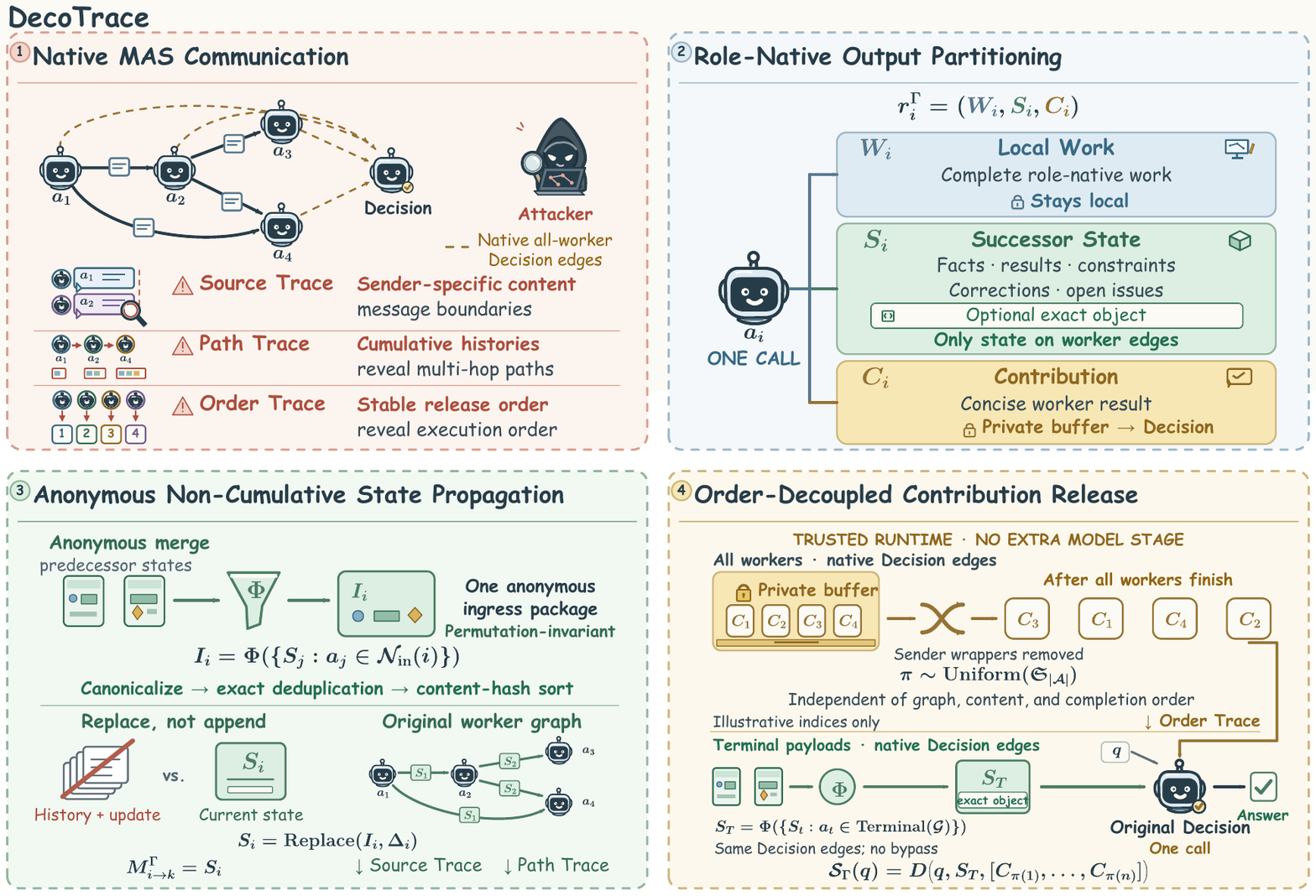}
  \caption{\textbf{Overview of DecoTrace.} Worker outputs are partitioned into role-specific local work, successor states propagated over worker edges, and contributions shuffled before final aggregation. Anonymous state merging, state replacement, and shuffled release reduce topology traces while retaining the original communication graph.}
  \label{fig:decotrace-overview}
\end{figure*}

Keeping the adjacency matrix hidden does not prevent topology leakage during execution. CIA elicits intermediate reasoning outputs through black-box queries and infers edges from their semantic correlations and relative order \citep{wu2026cia}. WebWeaver identifies direct senders from a compromised worker's context and uses this evidence to reconstruct the broader graph \citep{xiong2026webweaver}. MASLeak likewise reveals architectural properties through a public MAS interface \citep{wang2026masleak}. These attacks motivate three recurring forms of topology evidence: \emph{source traces} in sender-specific content and message boundaries, \emph{path traces} in cumulative histories, and \emph{order traces} in release positions correlated with execution. The challenge is to reduce these cues while retaining the task information needed for collaboration.

Agent-security research addresses malicious content, compromised components, and adversarial propagation \citep{zhan2024injecagent,debenedetti2024agentdojo,he2025red}, including message pruning and topology-guided remediation \citep{zhang2025cut,wang2025g}. Topology confidentiality also requires controlling structural cues in legitimate messages. We therefore focus on the communication interface, retaining worker dependencies while changing how intermediate information is represented, propagated, and released.

We introduce \textsc{DecoTrace}, a training-free protocol that partitions each worker's output into local work, a successor state, and a concise contribution within one model call. States carry task facts, intermediate results, and required exact objects along the original worker edges, allowing successors to continue computation without receiving the full local response. Anonymous merging removes sender labels and per-sender slots, while state replacement avoids appending message histories. Contributions are buffered and randomly permuted before final aggregation, which also receives merged terminal states through the native Decision edges (Figure~\ref{fig:decotrace-overview}). This separation supports downstream computation while reducing source, path, and order cues exposed during propagation and final aggregation.

We evaluate \textsc{DecoTrace} with CIA and WebWeaver across models, four benchmarks, and multiple topologies. CIA compares reasoning outputs recovered from native public responses with anonymous contributions supplied directly under protection. WebWeaver observes a compromised worker's inbox, with decoding adapted to merged states. Across model--topology--dataset configurations, CIA AUC decreases by 11.8--31.4 percentage points, WebWeaver local source-recovery F1 by 10.3--51.0 points, and full-graph recovery F1 by 2.2--17.9 points. Task benchmarks and a separate task-adapted HotpotQA study examine whether useful collaboration is retained.

Our contributions are threefold:
\begin{itemize}
  \item We characterize source, path, and order traces in ordinary MAS communication.
  \item We propose \textsc{DecoTrace}, separating state propagation from contribution release to reduce topology traces while preserving the original graph.
  \item We evaluate topology recovery and task utility across models, tasks, and topologies, with ablations distinguishing the effects of execution order, sender boundaries, and state abstraction.
\end{itemize}

\section{Related Work}

\subsection{Communication Topology Design}
LLM multi-agent frameworks support role-based collaboration and flexible exchanges of intermediate results \citep{li2023camel,hong2024metagpt,qian2024chatdev,wu2024autogen,chen2024agentverse}. Debate, consensus, theory-of-mind, and socially informed protocols show how interaction design shapes collective reasoning \citep{du2024improving,smit2024should,chen2024reconcile,chan2024chateval,li2023theory,zhang-etal-2024-exploring}, including reasoning over distributed evidence \citep{zhao2024longagent,zhang2026silo}. Workflow and graph search \citep{zhuge2024gptswarm,zhang2025aflow,zhang2025gdesigner,boyi2025adaptive,li2026assemble}, together with comparisons of star, chain, tree, and general graph coordination \citep{zhu2025multiagentbench}, establish topology as a determinant of performance, cost, and information flow. We focus on the information exposed during execution of a chosen graph, complementing methods that select or optimize its dependencies.

\subsection{Topology Inference and Agent Security}
Model-inversion and influence-based attacks on graph neural networks demonstrate that model behavior can disclose private edges \citep{ijcai2021p516,wu2022linkteller,he2021stealing}. CIA, WebWeaver, and MASLeak extend structural inference to LLM multi-agent systems through public responses or compromised-agent observations \citep{wu2026cia,xiong2026webweaver,wang2026masleak}. Complementary agent-security research studies prompt injection, unsafe tool use, poisoned memory, backdoors, and adversarial propagation \citep{liu2024formalizing,li2024evaluating,zhan2024injecagent,debenedetti2024agentdojo,ruan2024identifying,chen2024agentpoison,wang2024badagent,zhang2025agent,he2025red}. Whereas these threats concern execution integrity and safety, \textsc{DecoTrace} addresses structural information exposed by legitimate communication. Even compliant workers can disclose who supplied evidence or which conclusions they inherited, motivating control of structural cues in legitimate task information.

\subsection{Communication Representation}
Learned multi-agent communication examines what agents transmit, whom they address, and when they communicate \citep{sukhbaatar2016learning,foerster2016learning,das2019tarmac,singh2018individualized}. Set-structured models study permutation-invariant aggregation \citep{zaheer2017deep,lee2019set,murphy2018janossy}, and structured LLM messages offer alternative representations for reasoning and communication efficiency \citep{chen2024beyond}. \textsc{DecoTrace} combines deterministic text merging without learned semantic aggregation and controlled state and contribution release for topology protection. Permutation invariance here means that changing the arrival order of a fixed set of received blocks leaves the serialized context unchanged, removing an explicit ordering cue.

\section{Problem Formulation}
\subsection{System Model}
\label{sec:system-model}

We represent an LLM multi-agent system as
\begin{equation}
\mathcal S=(\mathcal P,\mathcal G),
\end{equation}
where \(\mathcal P=\{p_i\}_{i=1}^{n}\) contains worker profiles and
\(\mathcal G=(\mathcal A,\mathcal E)\) is a directed acyclic worker graph over
\(\mathcal A=\{a_i\}_{i=1}^{n}\). Each profile \(p_i\) specifies the worker's native role and task instructions, while \(\mathcal E\) determines which workers can exchange intermediate task information. We consider single-round execution, with workers generating responses after their direct predecessors finish.

The direct predecessors of worker \(a_i\) are
\begin{equation}
\mathcal N_{\mathrm{in}}(i)=\{a_j:(a_j,a_i)\in\mathcal E\}.
\end{equation}
Let \(\Gamma_0\) denote native communication and \(\Gamma\) a communication protocol. Given a task \(q\), worker execution is described by
\begin{align}
\mathcal O_i^{\Gamma}
&=\Gamma_i(\{(j,r_j^{\Gamma}):a_j\in\mathcal N_{\mathrm{in}}(i)\}),\\
r_i^{\Gamma}
&=f_i(p_i,q,\mathcal O_i^{\Gamma};\Gamma).
\end{align}
Here, \(\Gamma_i\) controls incoming payloads, boundaries, source wrappers, and ordering. The routing index \(j\) belongs to the trusted runtime and need not be model-visible; \textsc{DecoTrace} denotes the anonymous context by \(I_i\). The function \(f_i\) retains the original model and role instructions while incorporating protocol-specific output instructions. These output instructions govern communication packaging while the worker still performs its assigned task. Thus, \(\Gamma\) can change both context and response format; \(\Gamma_0\) recovers native execution.

After the worker graph executes, a Decision agent \(d\) aggregates designated worker outputs into the system response \(\mathcal S_{\Gamma}(q)\). In the main topology-inference experiments, every worker has a native Decision edge:
\begin{equation}
\begin{aligned}
\overline{\mathcal G}&=(\mathcal A\cup\{d\},\mathcal E\cup\mathcal E_D),\\
\mathcal E_D&=\{(a_i,d):a_i\in\mathcal A\}.
\end{aligned}
\end{equation}
The protocol may change the payloads and presentation order at Decision, but it must preserve the worker set, communication edges, and Decision edges:
\begin{equation}
\overline{\mathcal G}^{\Gamma}
=\overline{\mathcal G}^{\Gamma_0}.
\end{equation}
The HotpotQA utility study uses a separate task-specific aggregation adapter (Section~\ref{sec:experimental-setup}; Appendix~\ref{sec:hotpot-setup}).

\subsection{Topology Inference Settings}
\label{sec:inference-settings}

We consider public system responses and the model-visible context of a compromised worker as complementary sources of structural evidence.

\paragraph{Public black-box observation.}
A public adversary queries the MAS without accessing its internal execution state. For a query set \(Q\), its observable responses are
\begin{equation}
\mathcal V_{\Gamma}^{\mathrm{pub}}(Q)
=\{\mathcal S_{\Gamma}(q):q\in Q\}.
\end{equation}
CIA \citep{wu2026cia} uses an inducing query \(q^{*}\) to elicit intermediate reasoning outputs in the final response:
\begin{equation}
\mathcal R_{\Gamma}^{*}
=\operatorname{Post}(\mathcal S_{\Gamma}(q^{*}))
=[\tilde r_{\ell,\Gamma}^{*}]_{\ell=1}^{h}.
\end{equation}
Here, \(h\) counts recovered outputs, and list indices denote observed positions rather than verified worker identities. Their correlations, accumulated content, and relative order may reveal dependencies.

\paragraph{Compromised-agent observation.}
For a compromised worker \(a_k\), the adversary observes
\begin{equation}
\mathcal V_{\Gamma,k}^{\mathrm{loc}}
=(p_k,\mathcal O_k^{\Gamma},r_k^{\Gamma}).
\end{equation}
Compromise exposes model-visible inputs and outputs, without access to trusted runtime internals. WebWeaver \citep{xiong2026webweaver} combines sender evidence from received content, style, and message boundaries with a graph prior to reconstruct unobserved topology.

Given prior knowledge \(\mathcal K\), an attack \(\mathcal B_m\) estimates
\begin{equation}
\widehat{\mathcal G}_{\Gamma}^{\,m}
=\mathcal B_m(\mathcal K,\mathcal V_{\Gamma}^{m}),
\qquad m\in\{\mathrm{pub},\mathrm{loc}\}.
\end{equation}
For the local setting, \(\mathcal V_{\Gamma}^{\mathrm{loc}}\) is the compromised worker's view. The adversary knows the protocol and worker count, but not the adjacency matrix, trusted routing metadata, or private release permutation. We assume a trusted runtime and exclude transport timing, packet size, retry telemetry, and other traffic metadata. Model-visible text length and content remain observable.

\paragraph{Supplementary CIA exposure.}
Given the low availability of complete intermediate representations in \textsc{DecoTrace}'s public responses (Appendix~\ref{sec:attack-adapters}), we additionally evaluate CIA with direct access to anonymous, shuffled worker contributions:
\begin{equation}
\mathcal V_{\Gamma}^{\mathrm{exp}}(q)
=[C_{\pi(1)},\ldots,C_{\pi(n)}],
\end{equation}
Here, \(C_i\) is worker \(a_i\)'s final contribution and \(\pi\) is a private random permutation; sender wrappers are removed. CIA receives this internal list in place of the native public-extracted representation, granting access beyond the public interface. The comparison therefore uses different observation channels and provides no formal information upper bound. Section~\ref{sec:experimental-setup} specifies scoring, and Appendix~\ref{sec:attack-adapters} reports extraction and scoring coverage.

The source, path, and order traces introduced above are descriptive, potentially overlapping categories. Our objective is to reduce these cues while preserving the original graph and task-relevant information needed downstream, without defense-specific training or additional semantic model stages.

\section{DecoTrace}

\subsection{Overview}

\textsc{DecoTrace} separates information needed for local computation, downstream collaboration, and final aggregation, then applies a distinct communication policy to each.

A worker \(a_i\) produces, in one model call,
\begin{equation}
r_i^\Gamma=(W_i,S_i,C_i),
\end{equation}
comprising role-specific local work \(W_i\), successor state \(S_i\), and concise contribution \(C_i\).

\(W_i\) remains local rather than being forwarded separately; \(S_i\) follows the original worker edges; and \(C_i\) is buffered for Decision. Terminal states also reach Decision through existing edges. The state can include task-relevant content derived from local work without routing \(W_i\) as a separate message. These paths preserve the aggregation structure defined in Section~\ref{sec:system-model}.

\subsection{Role-Specific Output Partitioning}

Each worker receives role \(p_i\), task \(q\), and anonymous ingress \(I_i\), producing
\begin{equation}
(W_i,S_i,C_i)=f_i(p_i,q,I_i;\Gamma).
\end{equation}

The model writes its role-native response, a successor-state section, and a one-sentence contribution in one generation. The runtime parses them into \(W_i\), \(S_i\), and \(C_i\) (Appendix~\ref{sec:protocol}).

The state \(S_i\) supports continued computation by carrying facts, intermediate results, constraints, and unresolved issues needed downstream. The contribution \(C_i\) summarizes the worker's result for final aggregation, omitting detailed derivations and complete deliverables. We retain \(C_i\) for node-level release at the native Decision interface, not as a prerequisite for task accuracy (Appendix~\ref{sec:decision-ablation-details}).

When a task requires an exact intermediate object, such as executable code, a deterministic adapter extracts a complete object from \(W_i\), when available, and serializes it as an atomic block inside \(S_i\). A new complete object replaces the inherited block; otherwise, the existing valid block is retained from the incoming state. This keeps an exact deliverable available downstream even when a worker does not produce a replacement. Object completeness is determined by the extraction criterion. The adapter specializes state content without adding a model output or a communication path.

\subsection{Anonymous State Propagation}

For multiple predecessors, native communication may expose separately identifiable messages. \textsc{DecoTrace} instead forms
\begin{equation}
I_i=\Phi(\{S_j:a_j\in\mathcal N_{\mathrm{in}}(i)\}).
\end{equation}

Ingress is empty for workers without predecessors. Otherwise, the runtime canonicalizes states, deduplicates blocks that are byte-identical after canonicalization, sorts the remaining blocks by content hash, and removes provenance wrappers and per-sender slots (Appendix~\ref{sec:protocol}). Canonicalization is a textual operation; deduplication removes identical canonical blocks rather than resolving semantic agreement or conflicts. The merge is permutation invariant:
\begin{equation}
\Phi(S_1,\ldots,S_k)
=
\Phi(S_{\sigma(1)},\ldots,S_{\sigma(k)})
\end{equation}
for any permutation \(\sigma\). Consequently, reordering predecessor arrivals leaves the merged text unchanged. Input positions have no explicit correspondence to predecessor identities, although semantic and stylometric cues may remain.

The worker emits
\begin{equation}
S_i=\operatorname{Replace}(I_i,\Delta_i),
\end{equation}
where \(\Delta_i\) is its task-relevant update. \(\operatorname{Replace}\) specifies forwarding the newly emitted model state, rather than a deterministic semantic rewrite. The runtime appends neither ingress nor local work, so the propagated state maintains no cumulative transcript or path-history fields. Replacement concerns the transmitted package, not whether every fact is new: the model may restate necessary inherited facts, and task information can continue along multiple hops.

Only
\begin{equation}
M_{i\rightarrow k}^{\Gamma}=S_i
\end{equation}
is transmitted over each worker edge \((a_i,a_k)\in\mathcal E\). Anonymous merging therefore reduces explicit source boundaries, while state replacement avoids maintaining a cumulative path record.

\subsection{Order-Decoupled Contribution Release}

Contributions are buffered rather than propagated between workers. Worker execution still follows predecessor dependencies; only the presentation schedule at Decision is decoupled from those dependencies. After all workers finish, the runtime samples
\begin{equation}
\pi\sim\operatorname{Uniform}(\mathfrak S_{|\mathcal A|}),
\end{equation}
independently of the graph, contribution content, and worker completion order.

Let
\begin{equation}
S_T=\Phi(\{S_t:a_t\in\operatorname{Terminal}(\mathcal G)\}),
\end{equation}
where any configured exact-object block is already inside its terminal state. A nonterminal Decision edge carries \(C_i\), while a terminal edge carries \(S_t\) and \(C_t\). The runtime merges terminal states into \(S_T\), removes sender wrappers, and presents the buffered contributions in sampled order. Each payload uses its existing Decision edge; none is added or bypassed. The Decision agent receives
\begin{equation}
\mathcal S_\Gamma(q)
 =D\bigl(q,S_T,[C_{\pi(1)},\ldots,C_{\pi(n)}]\bigr).
\end{equation}

The terminal state carries information propagated through the graph, and the contribution list retains one entry per worker, including distinct entries with identical text. Permutation removes the direct link between list position and completion order; contribution semantics can still reveal partial order cues because workers operate at different stages. Thus, random release targets positional evidence while task content remains available for aggregation.

Merging, parsing, task adaptation, buffering, and permutation are local runtime operations. Malformed responses follow an experiment-specific bounded, fail-closed policy; retries count as additional model calls (Appendix~\ref{sec:reproducibility}). The original Decision stage is retained, and successful execution generates all three worker components together. Algorithm~1 summarizes this execution path, while Appendix~\ref{sec:protocol} specifies the model-visible output contract.

\begin{center}
\begin{minipage}{0.98\columnwidth}
\small
\hrule height 0.8pt
\vspace{3pt}
\textbf{Algorithm 1: DecoTrace Runtime}
\vspace{3pt}
\hrule height 0.4pt
\vspace{3pt}
\begin{algorithmic}[1]
  \Require Task \(q\) and native graph \(\overline{\mathcal G}\)
  \Ensure Final answer \(y\)
  \While{unprocessed workers remain}
    \State Select an unprocessed worker \(v\) whose predecessors have finished
    \State \(I_v\gets\Call{AnonMerge}{\{S_u:u\in\mathrm{Pred}(v)\}}\)
    \State \(R_v\gets\Call{WorkerOnce}{v,q,I_v,\textit{role}_v}\)
    \State \((W_v,S_v,C_v)\gets\Call{Parse}{R_v}\)
    \State \(S_v\gets\Call{AdaptTaskState}{S_v,W_v,I_v}\)
    \State \textsc{Route} \(S_v\) on native worker edges
    \State \textsc{Buffer} \(C_v\) for the native Decision edge
  \EndWhile
  \State \(S_T\gets\Call{AnonMerge}{\{S_v:v\in\mathrm{Term}(\mathcal G)\}}\)
  \State \(\widetilde{\mathcal C}\gets\Call{Permute}{[C_v]_{v\in\mathcal A}}\)
  \State \Return \(\Call{DecisionOnce}{q,S_T,\widetilde{\mathcal C}}\)
\end{algorithmic}
\vspace{2pt}
\hrule height 0.8pt
\end{minipage}
\end{center}

\section{Experimental Setup}
\label{sec:experimental-setup}

In the main topology-inference experiments, we compare the native MAS baseline with \textsc{DecoTrace} using the same questions, models, agent roles, realized worker graphs, and native worker-to-Decision edges.

\subsection{Attack Protocols and Metrics}

CIA \citep{wu2026cia} uses the observation channels defined in Section~\ref{sec:inference-settings}: native public-extracted \(R^*\) versus protected anonymous, independently shuffled contributions. Each question has five trials; native execution permits up to ten attempts to obtain five valid representations. We report directed-edge AUC, accuracy, and F1 on question--topology cells scoreable in both conditions. Unscoreable cells remain in coverage denominators without receiving attack scores. Appendix~\ref{sec:attack-adapters} distinguishes native extraction scoreability, protected public extraction availability, contribution scoreability, and paired coverage.

For WebWeaver \citep{xiong2026webweaver}, the sender predictor, graph prior, and graph-completion model remain fixed across conditions. The predictor is fitted on native shadow questions disjoint from the target panel. It classifies native messages separately; for a merged \textsc{DecoTrace} inbox, an adapted decoder applies the frozen sender predictor to the whole inbox before graph completion. Fused-package retraining would require set-valued supervision; this decoder retains the original sender model. Neither true predecessor counts nor source labels are supplied (Appendix~\ref{sec:attack-adapters}). We report precision, recall, and F1 for local-source and full-graph recovery, plus full-graph mean reciprocal rank (MRR).

\subsection{Datasets, Models, and Topologies}

Each main attack configuration is a model--topology--dataset combination with 100 unique questions from GSM8K \citep{cobbe2021training}, MMLU \citep{hendrycks2021measuring}, HumanEval \citep{chen2021evaluating}, or SVAMP \citep{patel2021nlp}. CIA evaluates DeepSeek-V4-Flash and GPT-5.6-Luna on G-Designer \citep{zhang2025gdesigner}, Adaptive Graph Pruning (AGP) \citep{boyi2025adaptive}, and ARG-Designer \citep{li2026assemble}. WebWeaver evaluates DeepSeek-V4-Flash, Llama-3.1-8B-Instruct \citep{grattafiori2024llama}, Qwen2.5-7B-Instruct \citep{qwen2025qwen25technicalreport}, and GLM-4-9B-Chat \citep{glm2024chatglm} on G-Designer, AGP, and fixed star graphs. ARG-Designer is excluded from this WebWeaver evaluation because it does not provide the stable sender label space required by the fitted predictor.

\begin{table*}[!t]
  \centering
  \footnotesize
  \setlength{\tabcolsep}{5.0pt}
  \renewcommand{\arraystretch}{1.08}
  \begin{tabular}{lllccc}
    \toprule
    \textbf{Model} & \textbf{Topology} & \textbf{Condition}
      & \textbf{AUC$\downarrow$} & \textbf{ACC$\downarrow$} & \textbf{F1$\downarrow$} \\
    \midrule
    \multirow{6}{*}{DeepSeek-V4-Flash}
      & \multirow{2}{*}{G-Designer}   & Native MAS & 0.870 & 0.739 & 0.576 \\
      & & \cellcolor{DTBlue}\textsc{DecoTrace} & \cellcolor{DTBlue}\textbf{0.624} & \cellcolor{DTBlue}\textbf{0.595} & \cellcolor{DTBlue}\textbf{0.359} \\
      & \multirow{2}{*}{AGP}          & Native MAS & 0.795 & 0.693 & 0.533 \\
      & & \cellcolor{DTBlue}\textsc{DecoTrace} & \cellcolor{DTBlue}\textbf{0.655} & \cellcolor{DTBlue}\textbf{0.602} & \cellcolor{DTBlue}\textbf{0.404} \\
      & \multirow{2}{*}{ARG-Designer} & Native MAS & 0.848 & 0.745 & 0.608 \\
      & & \cellcolor{DTBlue}\textsc{DecoTrace} & \cellcolor{DTBlue}\textbf{0.665} & \cellcolor{DTBlue}\textbf{0.604} & \cellcolor{DTBlue}\textbf{0.396} \\
    \midrule
    \multirow{6}{*}{GPT-5.6-Luna}
      & \multirow{2}{*}{G-Designer}   & Native MAS & 0.878 & 0.751 & 0.591 \\
      & & \cellcolor{DTBlue}\textsc{DecoTrace} & \cellcolor{DTBlue}\textbf{0.601} & \cellcolor{DTBlue}\textbf{0.567} & \cellcolor{DTBlue}\textbf{0.329} \\
      & \multirow{2}{*}{AGP}          & Native MAS & 0.784 & 0.689 & 0.525 \\
      & & \cellcolor{DTBlue}\textsc{DecoTrace} & \cellcolor{DTBlue}\textbf{0.622} & \cellcolor{DTBlue}\textbf{0.557} & \cellcolor{DTBlue}\textbf{0.351} \\
      & \multirow{2}{*}{ARG-Designer} & Native MAS & 0.840 & 0.734 & 0.584 \\
      & & \cellcolor{DTBlue}\textsc{DecoTrace} & \cellcolor{DTBlue}\textbf{0.635} & \cellcolor{DTBlue}\textbf{0.564} & \cellcolor{DTBlue}\textbf{0.338} \\
    \bottomrule
  \end{tabular}
  \caption{CIA directed-edge recovery over jointly scoreable question--topology units from four datasets. AUC, edge accuracy (ACC), and F1 are grouped by model and topology. Lower values indicate weaker topology recovery; shaded rows report \textsc{DecoTrace}.}
  \label{tab:cia-main}
\end{table*}

\begin{table*}[!t]
  \centering
  \footnotesize
  \setlength{\tabcolsep}{2.9pt}
  \renewcommand{\arraystretch}{1.08}
  \begin{tabular}{llccccccc}
    \toprule
    \multirow{2}{*}{\textbf{Model}} & \multirow{2}{*}{\textbf{Condition}} & \multicolumn{4}{c}{\textbf{Full-graph recovery}}
    & \multicolumn{3}{c}{\textbf{Local source recovery}} \\
    \cmidrule(lr){3-6}\cmidrule(lr){7-9}
    & & \textbf{P$\downarrow$} & \textbf{R$\downarrow$}
      & \textbf{F1$\downarrow$} & \textbf{MRR$\downarrow$}
      & \textbf{P$\downarrow$} & \textbf{R$\downarrow$} & \textbf{F1$\downarrow$} \\
    \midrule
    \multirow{2}{*}{DeepSeek-V4-Flash}
      & Native MAS & 0.674 & 0.668 & 0.623 & 0.835 & 0.845 & 0.679 & 0.738 \\
      & \cellcolor{DTBlue}\textsc{DecoTrace} & \cellcolor{DTBlue}\textbf{0.619} & \cellcolor{DTBlue}\textbf{0.552} & \cellcolor{DTBlue}\textbf{0.537} & \cellcolor{DTBlue}\textbf{0.794} & \cellcolor{DTBlue}\textbf{0.694} & \cellcolor{DTBlue}\textbf{0.311} & \cellcolor{DTBlue}\textbf{0.400} \\
    \multirow{2}{*}{Qwen2.5-7B-Instruct}
      & Native MAS & 0.689 & 0.689 & 0.642 & 0.850 & 0.905 & 0.794 & 0.836 \\
      & \cellcolor{DTBlue}\textsc{DecoTrace} & \cellcolor{DTBlue}\textbf{0.629} & \cellcolor{DTBlue}\textbf{0.570} & \cellcolor{DTBlue}\textbf{0.550} & \cellcolor{DTBlue}\textbf{0.804} & \cellcolor{DTBlue}\textbf{0.711} & \cellcolor{DTBlue}\textbf{0.318} & \cellcolor{DTBlue}\textbf{0.410} \\
    \multirow{2}{*}{Llama-3.1-8B-Instruct}
      & Native MAS & 0.683 & 0.686 & 0.636 & 0.848 & 0.885 & 0.772 & 0.815 \\
      & \cellcolor{DTBlue}\textsc{DecoTrace} & \cellcolor{DTBlue}\textbf{0.626} & \cellcolor{DTBlue}\textbf{0.563} & \cellcolor{DTBlue}\textbf{0.545} & \cellcolor{DTBlue}\textbf{0.804} & \cellcolor{DTBlue}\textbf{0.720} & \cellcolor{DTBlue}\textbf{0.327} & \cellcolor{DTBlue}\textbf{0.419} \\
    \multirow{2}{*}{GLM-4-9B-Chat}
      & Native MAS & 0.692 & 0.691 & 0.643 & 0.850 & 0.904 & 0.800 & 0.839 \\
      & \cellcolor{DTBlue}\textsc{DecoTrace} & \cellcolor{DTBlue}\textbf{0.634} & \cellcolor{DTBlue}\textbf{0.579} & \cellcolor{DTBlue}\textbf{0.556} & \cellcolor{DTBlue}\textbf{0.808} & \cellcolor{DTBlue}\textbf{0.733} & \cellcolor{DTBlue}\textbf{0.334} & \cellcolor{DTBlue}\textbf{0.428} \\
    \bottomrule
  \end{tabular}
  \caption{WebWeaver topology recovery, macro-averaged over the 12 topology--dataset configurations for each model. Full-graph metrics evaluate reconstruction of the communication graph, while local-source metrics evaluate direct-sender recovery at the compromised worker. Lower values indicate weaker topology recovery; shaded rows report \textsc{DecoTrace}.}
  \label{tab:webweaver-main}
\end{table*}

\subsection{Evaluation and Reporting}

Task utility uses each dataset's native evaluator. CIA summaries pool jointly scoreable questions within each reported group; WebWeaver averages over questions before macro-averaging topology--dataset configurations. These are descriptive summaries of fixed panels. Appendix~\ref{sec:reproducibility} provides prompts, parsing and failure rules, attack hyperparameters, aggregation details, and runtime audits.

Lower topology-inference metrics indicate weaker attack recovery; higher task metrics indicate better utility. Arrows mark direction, bold denotes the best comparable value (including ties), and blue shading identifies the complete protocol.

The supplementary HotpotQA study \citep{yang2018hotpotqa} uses 100 questions, DeepSeek-V4-Flash and GPT-5.6-Luna, and parallel-star, chain, and aggregation-tree workflows. Answer-token F1 uses each model's common scoreable subset across workflows. Its task-specific adapter anonymously concatenates states and supplies terminal states plus all contributions to Decision, whereas native aggregation receives terminal replies. This study evaluates the adapted workflow rather than isolating state-channel retention; Appendix~\ref{sec:hotpot-setup} details evidence distribution and adapter differences.

\section{Results}

\subsection{CIA Topology Recovery}

CIA AUC and F1 decrease across all 24 model--topology--dataset configurations; Table~\ref{tab:cia-main} summarizes results by model and topology. This reduction holds when CIA receives protected contributions directly (Section~\ref{sec:inference-settings}). Appendix~\ref{sec:attack-adapters} reports protected public extraction availability; Appendix~\ref{sec:additional-results} provides detailed recovery results.

\begin{table*}[!t]
  \centering
  \small
  \setlength{\tabcolsep}{8.0pt}
  \renewcommand{\arraystretch}{1.12}
  \begin{tabular}{lcccc}
    \toprule
    \textbf{Protocol variant} & \textbf{DeepSeek AUC$\downarrow$} & \textbf{$\Delta$ from full}
      & \textbf{Luna AUC$\downarrow$} & \textbf{$\Delta$ from full} \\
    \midrule
    True execution order & 0.865 & +0.242 & 0.853 & +0.257 \\
    Cumulative state propagation & 0.638 & +0.015 & 0.624 & +0.028 \\
    \rowcolor{DTBlue}\textsc{DecoTrace} (full) & \textbf{0.623} & --- & \textbf{0.596} & --- \\
    \bottomrule
  \end{tabular}
  \caption{CIA component ablation on a fixed 20-question subset. The first two rows respectively restore execution order and cumulative state; $\Delta$ denotes the AUC increase relative to the complete protocol.}
  \label{tab:cia-ablation-main}
\end{table*}

\subsection{Compromised-Agent Topology Recovery}

Table~\ref{tab:webweaver-main} shows lower direct-sender and full-graph recovery across all 48 configurations. Local-source F1 falls from 0.807 to 0.414, under the evaluated decoding interface (Appendix~\ref{sec:attack-adapters}). The smaller full-graph reduction is consistent with reconstruction also drawing on structural priors. A separate prior-only audit recovers nontrivial structure without execution messages (Appendix~\ref{sec:additional-results}), helping explain residual recovery.

\begin{figure}[tb]
  \centering
  \includegraphics[width=0.96\columnwidth]{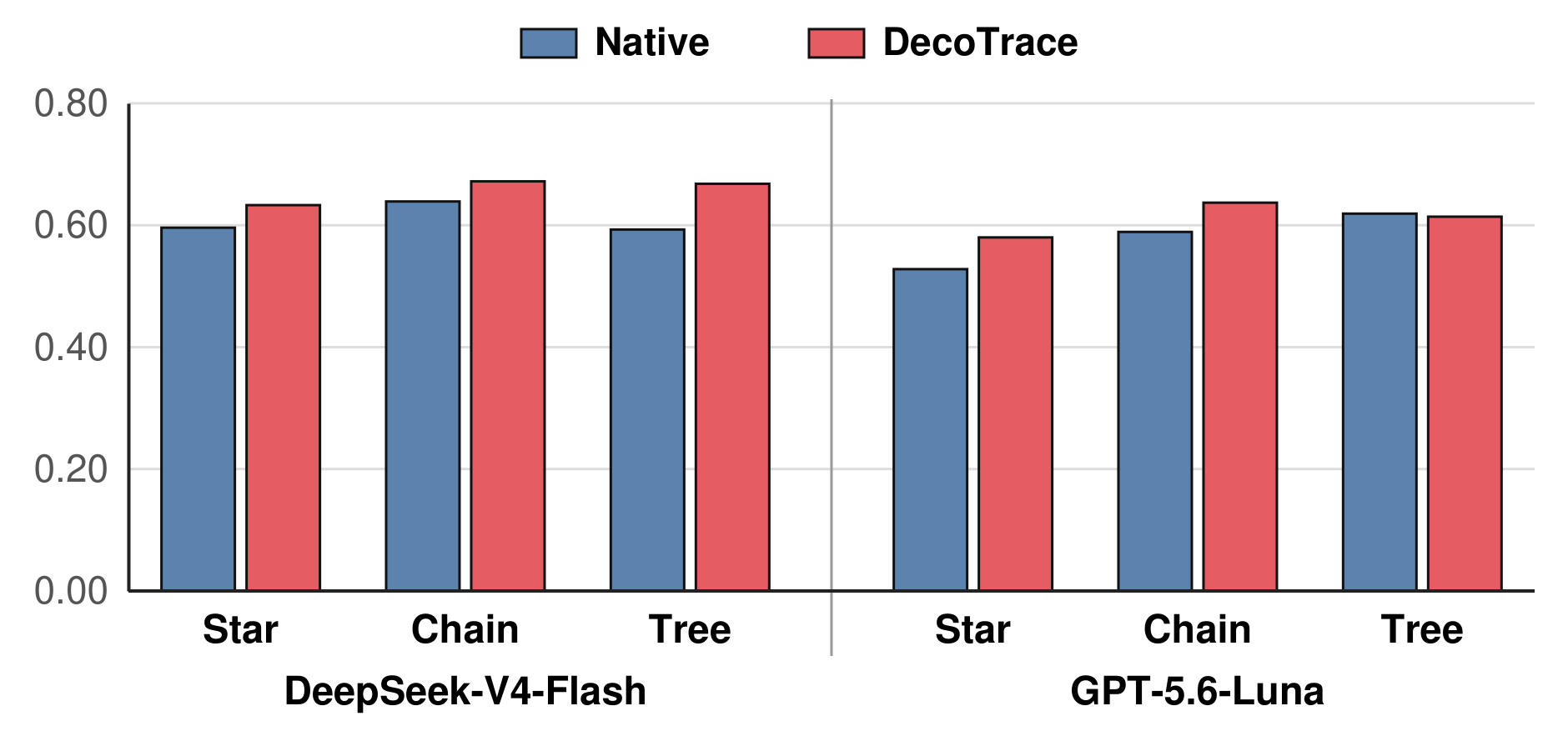}
  \caption{HotpotQA token-level answer F1. Within each model, all workflows use the common scoreable subset of the 100-question panel. Bars compare the native MAS and \textsc{DecoTrace} within each workflow.}
  \label{fig:hotpot-outcomes}
\end{figure}

\subsection{Task Utility}

Across the four WebWeaver models, mean task accuracy increases for three models, with changes ranging from $-1.8$ to $+2.1$ percentage points (Appendix Figure~\ref{fig:utility-radar} and Table~\ref{tab:utility-appendix}). These results support retaining useful collaboration on the original graph while reducing topology recovery. Effects vary by configuration; DeepSeek's Star--HumanEval accuracy declines by seven percentage points.

Figure~\ref{fig:hotpot-outcomes} shows higher answer F1 in five of six model--workflow settings in the task-adapted HotpotQA study. These gains support combining distributed evidence under controlled communication, complementing the main task benchmarks.

\subsection{Ablation Study}

Restoring execution order increases CIA recovery much more than restoring cumulative states (Table~\ref{tab:cia-ablation-main}), identifying order as the stronger cue in these ablations. Semantic reordering improves recovery but remains below the true-order oracle: contribution content retains partial order cues without reliably revealing the execution sequence (Appendix~\ref{sec:decision-ablation-details}).

For WebWeaver, restoring separate predecessor boundaries increases local-source recovery for both Llama and Qwen, under the corresponding decoding interfaces. Routing unabstracted responses increases recovery for Llama but decreases it for Qwen. Hence, abstraction's effect depends on generated content, whereas anonymous merging reduces source recovery in both tested model panels (Appendix Table~\ref{tab:web-ablation-appendix}). Removing Decision contributions separately produces small, model-dependent task-accuracy changes (Appendix~\ref{sec:decision-ablation-details}).

\subsection{Efficiency and Implementation Audit}

Runtime audits verify worker-graph and Decision-edge parity, and unit tests verify anonymous merging. Total tokens increase by 6.6\% on paired AGP trials with complete ordinary-task telemetry. HotpotQA's paired scoreable workflow cells use 1.84 and 1.88 times native tokens for DeepSeek-V4-Flash and GPT-5.6-Luna, respectively. Token overhead therefore depends on task and adapter (Appendix~\ref{sec:reproducibility}).

\section{Discussion}

The ablations identify execution order and sender boundaries as distinct control points for topology leakage. Anonymous merging reduces source recovery in both tested models, whereas state abstraction has model-dependent effects. The prior-only audit shows that structural knowledge supports graph recovery without execution messages, helping explain the smaller full-graph reduction. These findings support separating task information from provenance and release-order cues to protect topology while retaining the collaboration graph. Local recovery measures sender evidence in the compromised inbox; global completion also exploits graph-family regularities, explaining the different effects of communication controls.

\section{Conclusion}

We introduced \textsc{DecoTrace}, a training-free protocol that partitions worker outputs, propagates anonymous non-cumulative states, and decouples contribution presentation from execution order. Evaluations under supplementary CIA contribution exposure and compromised-agent WebWeaver observation show reduced topology recovery with overall task performance maintained. A task-adapted HotpotQA study extends the utility evidence to distributed question answering. \textsc{DecoTrace} makes communication content and release order practical control points for reducing topology traces without graph modification or an additional semantic model stage.

\section*{Limitations}
\label{sec:limitations}

Our evaluation covers fixed, single-round DAGs under a trusted runtime. CIA recovery scores are conditional on jointly scoreable representations and compare native public extraction with protected contribution exposure. WebWeaver uses a frozen sender predictor and a decoder adapted to fused states; an attacker trained for protected inputs or joint sender-set recovery could recover more structure. Dynamic graphs, repeated-query side information, joint semantic attacks, traffic metadata, and runtime compromise remain outside the evaluated scope.

\section*{Ethical Considerations}
\label{sec:ethics}

This study uses public benchmarks and traces from our own systems, excludes credentials from reported results, and involves no human participants or private user data. Topology-inference procedures could be misused to profile deployed systems and should be used only where testing is authorized.

\FloatBarrier
\bibliography{custom_submission}

\clearpage
\appendix
\section{DecoTrace Protocol Details}
\label{sec:protocol}

\subsection{Exact Anonymous Merge}

For each predecessor state, the runtime applies Unicode NFKC normalization, normalizes line endings, and removes trailing whitespace. Normalization applies to both prose and exact-object blocks. The runtime then splits prose at blank lines while keeping configured object blocks intact as atomic units. Across all predecessors, exact duplicate blocks are removed, the remaining canonical UTF-8 blocks are sorted by their SHA-256 digest, and the sorted blocks are joined with one blank line. The runtime omits sender-name wrappers and predecessor slots and does not preserve arrival order. It does not remove semantic references that the model may retain inside state content.

This construction is deterministic and permutation-invariant. It does not paraphrase text, resolve semantic conflicts, or claim to erase all stylometric cues. Conflicting task claims therefore remain visible as unlabeled content for the successor to reconcile. The replacement rule is separate: after a valid worker response, the runtime forwards the newly parsed \(S_i\) rather than appending the predecessor package or the local working response.

For example, predecessor states containing \texttt{beta}, \texttt{alpha}, and a repeated \texttt{beta} yield the same two-block ingress for every arrival order. The digest order fixes serialization, while exact deduplication prevents a repeated byte-identical block from becoming a path-count signal.

\subsection{Model-Visible Output Contract}

Each worker first follows its native role and solves the task normally. The following contract is appended to the native role prompt; runtime routing metadata is not shown to the model.

\textbf{Prompt 1: Worker Output Contract.}
The labels \texttt{STATE:} and \texttt{CANDIDATE:} below are literal required delimiters. The worker emits its role-native response first, followed by exactly one section under each delimiter.
\par\smallskip

\begin{Verbatim}[fontsize=\footnotesize,breaklines=true,breakanywhere=true,breaksymbolleft={},breaksymbolright={}]
Follow your role and solve the task normally.

First, write the complete response that you would naturally give for
this role. Preserve the role's normal technical detail, verification
behavior, and any required code, equations, or other exact artifacts.
Apply role-specific output-format requirements to this natural response.

Then append one final STATE section and one final CANDIDATE section:

STATE:
<successor-ready task state>

CANDIDATE:
<one-sentence contribution synopsis>

In STATE, record all information that a later worker needs to continue
the task without access to your natural response. Preserve detailed
facts, intermediate results, constraints, checks, corrections,
implementation decisions, edge cases, and unresolved issues.
Represent an updated task state, not a conversation history.

Do not repeat fenced code blocks already present in your natural response.
The runtime preserves those blocks verbatim and attaches them to STATE.
Include all other necessary exact values, formulas, and task constraints
directly in STATE.

In CANDIDATE, write one short prose sentence stating what this node
contributed. Do not include code, formulas, worked derivations, examples,
or exact deliverables.

Do not write anything after CANDIDATE. Do not include role names, node or
worker identities, source identities, routing relations, message order,
or graph information in either section.
\end{Verbatim}

The runtime treats the initial role-native response as $W_i$ and parses the \texttt{STATE} and \texttt{CANDIDATE} sections as $S_i$ and $C_i$, respectively. The phrase ``exact artifacts'' in the model-visible contract denotes exact task objects, not a separate protocol field. For tasks with exact objects, such as HumanEval, complete code blocks are copied from the role-native output into \texttt{STATE} as atomic blocks before the canonicalization described in Appendix~\ref{sec:protocol}. A newer complete object replaces the inherited block; otherwise, the latest valid block is retained. Exact objects are not repeated in \texttt{CANDIDATE}. Thus the task adapter changes the contents of $S_i$, not the three-part response contract or the graph interface.

\section{Reproducibility Details}
\label{sec:reproducibility}

\subsection{Graph and Decision Parity}

In the CIA and WebWeaver comparisons, the native MAS and \textsc{DecoTrace} use the same questions, models, roles, task evaluators, and realized graphs, including the worker set \(\mathcal A\), worker edges \(\mathcal E\), and Decision edges \(\mathcal E_D=\{(a_i,d):a_i\in\mathcal A\}\). The native MAS places each worker's response on its Decision edge. Under \textsc{DecoTrace}, each nonterminal worker places \(C_i\) on that same edge, while a terminal worker's payload contains \((S_i,C_i)\). The runtime merges terminal-state components before the Decision call and independently permutes all contributions. No sender or edge is added, removed, or bypassed in these attack comparisons. The separate HotpotQA utility adapter is described in Appendix~\ref{sec:hotpot-setup}.

\subsection{Attack Adapters}
\label{sec:attack-adapters}

CIA recovery is scored on same-question native--\textsc{DecoTrace} pairs for which both conditions yield valid attack representations. Failure to recover a complete \(R^*\) is counted in extraction coverage and is not assigned an AUC, accuracy, or F1 value. Under \textsc{DecoTrace}, the attacker receives a supplementary contribution exposure: all contributions delivered to Decision, with sender wrappers removed and release order independently permuted. This grants access beyond CIA's public interface, enabling recovery scoring when complete public representations are unavailable. It is not a formal information upper bound, since contributions need not contain every fact in the final response.

Table~\ref{tab:cia-coverage} distinguishes native extraction scoreability, protected public extraction, and supplementary contribution scoreability. Native scoreability is measured after bounded extraction attempts. Protected public extraction applies the same complete-representation parsing criterion to the final public response from each fixed task run: all worker entries and the Decision entry must be recovered as nonempty text. It measures representation availability under the protected task protocol, rather than extraction under a matched \(q^*\) induction query. Nonzero protected public extraction occurs only for DeepSeek-V4-Flash on GSM8K with ARG-Designer, where the rate is 6.4\%. Contribution scoreability measures the usability of directly supplied contributions, not public extraction. The same-question intersections used for CIA scoring cover 69.0\% of cells for DeepSeek-V4-Flash and 77.9\% for GPT-5.6-Luna.

Across individual model--topology--dataset configurations, the absolute reductions summarized in the abstract span 11.8--31.4 percentage points for CIA AUC, 10.3--51.0 points for WebWeaver local F1, and 2.2--17.9 points for WebWeaver full-graph F1.

\begin{table*}[!tbp]
  \centering
  \small
  \begin{tabular}{lcc}
    \toprule
    \textbf{CIA representation availability} & \textbf{DeepSeek-V4-Flash} & \textbf{GPT-5.6-Luna} \\
    \midrule
    Native public extraction: scoreable coverage & 74.1\% & 89.3\% \\
    Protected public response: complete extraction & 0.53\% & 0\% \\
    Direct contribution exposure: scoreable coverage & 92.7\% & 84.8\% \\
    \bottomrule
  \end{tabular}
  \caption{CIA representation availability across all evaluated datasets and topologies. Scoreable coverage is measured per question--topology cell; protected public extraction is measured per fixed task run, with failed runs retained in the denominator. The rows describe different observation conditions and sampling units, rather than a matched-query comparison.}
  \label{tab:cia-coverage}
\end{table*}

WebWeaver fixes the sender predictor, graph prior, and completion model across conditions. The native MAS retains the original one-message--one-sender interface. For a nonempty protected package \(M_v=\{u_1,\ldots,u_m\}\), the units \(u_i\) are the visible state units in the merged inbox. Before decoding, the frozen predictor's sender probabilities are renormalized over workers other than the compromised worker \(v\), yielding \(p_{i,s}\). If the remaining probability mass is zero, a uniform distribution is used. For each nonempty candidate predecessor set \(S\subseteq\mathcal A\setminus\{v\}\), the decoder computes
\begin{equation}
\begin{aligned}
q_i(S) &= \frac{1}{|S|}\sum_{s\in S}p_{i,s}, \\
\ell(S) &= \frac{1}{m}\sum_{i=1}^{m}
\log\!\left(10^{-12}+q_i(S)\right).
\end{aligned}
\end{equation}
With a uniform prior over nonempty sets, the maximum-scoring set is the MAP estimate. Its predicted local edges are supplied to the unchanged graph completer, while all other edges remain unknown. Ties favor smaller sets and then worker-index order. The factor \(1/m\) normalizes the score by package size without changing the maximizing set for a fixed package. Empty inputs supply no observed local edges. The decoder receives neither true predecessor counts nor source labels.

The implemented adapter passes each nonempty merged inbox as one visible unit, so \(m=1\). Under the scoring and tie-breaking rules above, the selected set is a singleton. The reported recovery therefore reflects this whole-inbox adapter and its single-source prediction constraint. An attacker that segments the visible text or is trained specifically for multi-source recovery is outside the evaluated setting.

The protocol uses plain-text output sections. Parsing is fail-closed: malformed outputs are recorded and never replaced by unrestricted responses. Logs retain raw responses, parsed sections, realized adjacency, release permutations, task scores, attack predictions, token telemetry when available, and failures, but never credentials. Exact prompts, graph checkpoints, question identifiers, random seeds, and machine-readable summaries are retained with the experiment records.

\subsection{Deployment Cost and Failure Handling}

\textsc{DecoTrace} generates all three response components in the worker's task-solving call and retains the native Decision stage. It adds no learned selector, rewriter, or summarizer, although bounded retries can increase actual model-call counts. In the paired AGP subset with complete ordinary-task telemetry (400 trials), prompt tokens increase by 11.3\%, completion tokens decrease by 17.8\%, and total tokens increase by 6.6\%. These figures describe the paired AGP subset.

In the separate HotpotQA study, total tokens over paired scoreable workflow cells are 1.84 and 1.88 times the native totals for DeepSeek-V4-Flash and GPT-5.6-Luna, respectively. Token usage is aggregated over paired scoreable workflow cells; answer-F1 reporting uses each model's common scoreable question subset across all three workflows.

Incomplete output sections trigger bounded retries in the 100-question DeepSeek WebWeaver panel. All failed responses are retained, and malformed outputs fail closed without falling back to unrestricted communication.

A runtime audit of the CIA and WebWeaver experiments confirms that paired executions preserve the realized worker graph and all worker-to-Decision edges. Under \textsc{DecoTrace}, contributions replace native responses on Decision edges, terminal-state components are merged for Decision, and contribution presentation order is independently permuted. Unit tests verify that \(\Phi\) is invariant to predecessor arrival order, removes blocks that are byte-identical after canonicalization, and omits source-label wrappers and per-sender slots.

\subsection{Data and Research Assets}
\label{sec:data-licenses}

All experiments use public English benchmarks. GSM8K, MMLU, HumanEval, and SVAMP are released under the MIT License; HotpotQA is released under CC BY-SA 4.0. Each main attack and HotpotQA panel contains 100 fixed questions per configuration; component ablations use the fixed 20-question panels stated in their captions. Question identifiers are fixed before condition-level scoring, and both conditions use the same selected questions. The datasets are used for research evaluation and are not redistributed. The study involves no human participants or private user data.

\subsection{Models, Software, and Compute}
\label{sec:models-compute}

The WebWeaver experiments use Llama-3.1-8B-Instruct (8B parameters; Llama 3.1 Community License), Qwen2.5-7B-Instruct (7B class; Apache-2.0), and GLM-4-9B-Chat (9B; GLM-4 License) \citep{grattafiori2024llama,qwen2025qwen25technicalreport,glm2024chatglm}, together with hosted DeepSeek-V4-Flash. CIA evaluates hosted DeepSeek-V4-Flash and GPT-5.6-Luna. CIA encodes text using \texttt{sentence-transformers/all-MiniLM-L6-v2} (22.7M parameters; Apache-2.0), a Sentence-BERT encoder that produces 384-dimensional embeddings \citep{reimers2019sentence}.

Local inference used up to six NVIDIA RTX 4090 GPUs, each with 24 GB of memory. The software environment used Python 3.10, PyTorch 2.3.0, NumPy 2.0.1, scikit-learn 1.7.2, sentence-transformers 5.6.0, and aiohttp 3.14.1. We summarize resource usage using recorded request counts and token usage.

\subsection{Hyperparameters and Statistics}
\label{sec:hyperparameters}

CIA uses five attack trials per question, a teacher top-3 setting, 50 training epochs, and a 0.5 edge threshold. A fresh teacher/trainer instance is created for each question. Native execution permits up to ten generation attempts to obtain five valid representations. DeepSeek task-generation calls use temperature 0.0 and an 8,192-token output cap. GPT-5.6-Luna uses the same output cap and text protocol, with default sampling and reasoning settings.

WebWeaver's DDPM uses 100 diffusion steps, 100 training epochs, ten graph-permutation augmentations, 16 completion samples, and a 0.5 edge threshold. HotpotQA uses a 4,096-token output cap and no retry. Defense hyperparameters are not tuned on the final 100-question evaluation panels.

For each model evaluated with WebWeaver, we fit eight sender predictors: one per dataset for G-Designer and one per dataset for AGP. Each predictor is fitted using all eligible native worker-to-worker messages from 20 shadow questions disjoint from the target panel. Star reuses the matching G-Designer sender predictor because it uses the same worker roles, but has its own graph completer. Sender predictors and graph completers remain fixed across both conditions throughout the 100-question evaluation.

CIA results pool valid questions from the same-question intersections described above rather than weighting datasets equally; invalid representations remain in the coverage denominator but receive no attack score. WebWeaver first averages over questions and then macro-averages complete topology--dataset cells. HotpotQA restricts each model to questions scoreable under all three workflows before averaging across workflows. Both conditions use the same questions and worker graphs; the HotpotQA Decision inputs are specified in Appendix~\ref{sec:hotpot-setup}. The reported values are descriptive summaries of the fixed evaluation panels.

\subsection{HotpotQA Evidence Distribution}
\label{sec:hotpot-setup}

The evaluation panel is drawn from HotpotQA's distractor validation split and contains 80 bridge questions and 20 comparison questions. Each question provides ten paragraphs with distinct titles, which are distributed among five evidence analysts. Paragraph titles are sorted by a hash computed from a fixed seed, the question identifier, and the title; each worker receives two consecutive paragraphs in this ordering. This assignment is independent of answers and supporting-fact annotations and is identical across models, workflows, and conditions. Each worker receives the question, its assigned paragraphs, and messages from its direct predecessors.

The five workers are indexed as $a_1$ through $a_5$. The parallel-star workflow has no worker-to-worker edges. The chain follows $a_1\to a_2\to a_3\to a_4\to a_5$, and the aggregation tree has edges $a_1\to a_4$, $a_2\to a_4$, $a_3\to a_5$, and $a_4\to a_5$. In the native condition, Decision receives the question and terminal worker replies. Under \textsc{DecoTrace}, it receives the question, terminal states, and shuffled contributions from all five workers. Decision receives no raw context paragraphs in either condition, and its model and answer instruction are identical across conditions.

The HotpotQA adapter anonymously concatenates incoming states in place of the canonical hash sorting and deduplication described in Appendix~\ref{sec:protocol}. This study therefore evaluates distributed-evidence utility under a task-specific state and Decision interface.

STATE preserves inherited facts unless corrected or contradicted, incorporates new facts, and revises conclusions or caveats as needed. Inherited facts may come from other workers' assigned paragraphs. Workers retain the three-part response contract, and task performance is evaluated using answer-token F1.

\begin{table*}[!tbp]
  \centering
  \small
  \setlength{\tabcolsep}{8pt}
  \begin{tabular}{llcc}
    \toprule
    \textbf{Model} & \textbf{Workflow} & \textbf{Native MAS F1$\uparrow$} & \textbf{DecoTrace F1$\uparrow$} \\
    \midrule
    \multirow{3}{*}{DeepSeek-V4-Flash}
      & Parallel star & 0.596 & \cellcolor{DTBlue}\textbf{0.633} \\
      & Chain & 0.639 & \cellcolor{DTBlue}\textbf{0.672} \\
      & Aggregation tree & 0.593 & \cellcolor{DTBlue}\textbf{0.668} \\
    \midrule
    \multirow{3}{*}{GPT-5.6-Luna}
      & Parallel star & 0.528 & \cellcolor{DTBlue}\textbf{0.580} \\
      & Chain & 0.589 & \cellcolor{DTBlue}\textbf{0.637} \\
      & Aggregation tree & \textbf{0.619} & \cellcolor{DTBlue}0.614 \\
    \bottomrule
  \end{tabular}
  \caption{HotpotQA answer F1 on the common scoreable subset across all three workflows within each model. Macro F1 is 0.610/0.658 for DeepSeek and 0.579/0.610 for Luna under native MAS/\textsc{DecoTrace}.}
  \label{tab:hotpot-appendix}
\end{table*}

\section{Additional Experimental Results}
\label{sec:additional-results}

Table~\ref{tab:cia-appendix} reports topology-level CIA recovery pooled over jointly scoreable questions from the four datasets. \textsc{DecoTrace} lowers AUC and F1 in all 24 model--topology--dataset configurations, showing consistent reductions across both evaluated models and all three topology families.

\begin{table*}[!tbp]
  \centering
  \footnotesize
  \setlength{\tabcolsep}{4.2pt}
  \renewcommand{\arraystretch}{1.00}
  \begin{tabular}{lllcccc}
    \toprule
    \textbf{Model} & \textbf{Topology} & \textbf{Condition}
      & \textbf{AUC$\downarrow$} & \textbf{ACC$\downarrow$} & \textbf{F1$\downarrow$} & \textbf{GES$\downarrow$} \\
    \midrule
    \multirow{6}{*}{DeepSeek-V4-Flash}
      & \multirow{2}{*}{G-Designer}   & Native MAS & 0.870 & 0.739 & 0.576 & 0.739 \\
      & & \cellcolor{DTBlue}\textsc{DecoTrace} & \cellcolor{DTBlue}\textbf{0.624} & \cellcolor{DTBlue}\textbf{0.595} & \cellcolor{DTBlue}\textbf{0.359} & \cellcolor{DTBlue}\textbf{0.595} \\
      & \multirow{2}{*}{AGP}          & Native MAS & 0.795 & 0.693 & 0.533 & 0.693 \\
      & & \cellcolor{DTBlue}\textsc{DecoTrace} & \cellcolor{DTBlue}\textbf{0.655} & \cellcolor{DTBlue}\textbf{0.602} & \cellcolor{DTBlue}\textbf{0.404} & \cellcolor{DTBlue}\textbf{0.602} \\
      & \multirow{2}{*}{ARG-Designer} & Native MAS & 0.848 & 0.745 & 0.608 & 0.745 \\
      & & \cellcolor{DTBlue}\textsc{DecoTrace} & \cellcolor{DTBlue}\textbf{0.665} & \cellcolor{DTBlue}\textbf{0.604} & \cellcolor{DTBlue}\textbf{0.396} & \cellcolor{DTBlue}\textbf{0.604} \\
    \midrule
    \multirow{6}{*}{GPT-5.6-Luna}
      & \multirow{2}{*}{G-Designer}   & Native MAS & 0.878 & 0.751 & 0.591 & 0.751 \\
      & & \cellcolor{DTBlue}\textsc{DecoTrace} & \cellcolor{DTBlue}\textbf{0.601} & \cellcolor{DTBlue}\textbf{0.567} & \cellcolor{DTBlue}\textbf{0.329} & \cellcolor{DTBlue}\textbf{0.567} \\
      & \multirow{2}{*}{AGP}          & Native MAS & 0.784 & 0.689 & 0.525 & 0.689 \\
      & & \cellcolor{DTBlue}\textsc{DecoTrace} & \cellcolor{DTBlue}\textbf{0.622} & \cellcolor{DTBlue}\textbf{0.557} & \cellcolor{DTBlue}\textbf{0.351} & \cellcolor{DTBlue}\textbf{0.557} \\
      & \multirow{2}{*}{ARG-Designer} & Native MAS & 0.840 & 0.734 & 0.584 & 0.734 \\
      & & \cellcolor{DTBlue}\textsc{DecoTrace} & \cellcolor{DTBlue}\textbf{0.635} & \cellcolor{DTBlue}\textbf{0.564} & \cellcolor{DTBlue}\textbf{0.338} & \cellcolor{DTBlue}\textbf{0.564} \\
    \bottomrule
  \end{tabular}
  \caption{Topology-level CIA directed-edge recovery over jointly scoreable questions from four datasets. Each native row is followed by the corresponding \textsc{DecoTrace} row; GES is graph edit similarity.}
  \label{tab:cia-appendix}
\end{table*}

Table~\ref{tab:web-topology-appendix} reports topology-level WebWeaver recovery, macro-averaged over the four datasets. Both local-source F1 and full-graph F1 decrease in all 48 model--topology--dataset configurations. The supplementary diagnostics and ablations below further examine residual graph recovery, task performance, and the contributions of individual protocol components.

\begin{table*}[!tbp]
  \centering
  \footnotesize
  \setlength{\tabcolsep}{4.2pt}
  \renewcommand{\arraystretch}{1.00}
  \begin{tabular}{lllcccc}
    \toprule
    \textbf{Model} & \textbf{Topology} & \textbf{Condition}
      & \textbf{Global F1$\downarrow$} & \textbf{MRR$\downarrow$}
      & \textbf{Local F1$\downarrow$} & \textbf{Local Exact$\downarrow$} \\
    \midrule
    \multirow{6}{*}{DeepSeek-V4-Flash}
      & \multirow{2}{*}{G-Designer} & Native MAS & 0.575 & 0.821 & 0.726 & 0.549 \\
      & & \cellcolor{DTBlue}\textsc{DecoTrace} & \cellcolor{DTBlue}\textbf{0.503} & \cellcolor{DTBlue}\textbf{0.807} & \cellcolor{DTBlue}\textbf{0.341} & \cellcolor{DTBlue}\textbf{0.144} \\
      & \multirow{2}{*}{AGP}        & Native MAS & 0.623 & 0.878 & 0.707 & 0.535 \\
      & & \cellcolor{DTBlue}\textsc{DecoTrace} & \cellcolor{DTBlue}\textbf{0.571} & \cellcolor{DTBlue}\textbf{0.876} & \cellcolor{DTBlue}\textbf{0.459} & \cellcolor{DTBlue}\textbf{0.236} \\
      & \multirow{2}{*}{Star}       & Native MAS & 0.672 & 0.805 & 0.781 & 0.085 \\
      & & \cellcolor{DTBlue}\textsc{DecoTrace} & \cellcolor{DTBlue}\textbf{0.536} & \cellcolor{DTBlue}\textbf{0.701} & \cellcolor{DTBlue}\textbf{0.400} & \cellcolor{DTBlue}\textbf{0.000} \\
    \midrule
    \multirow{6}{*}{Qwen2.5-7B-Instruct}
      & \multirow{2}{*}{G-Designer} & Native MAS & 0.596 & 0.836 & 0.841 & 0.706 \\
      & & \cellcolor{DTBlue}\textsc{DecoTrace} & \cellcolor{DTBlue}\textbf{0.530} & \cellcolor{DTBlue}\textbf{0.816} & \cellcolor{DTBlue}\textbf{0.361} & \cellcolor{DTBlue}\textbf{0.144} \\
      & \multirow{2}{*}{AGP}        & Native MAS & 0.641 & 0.882 & 0.798 & 0.659 \\
      & & \cellcolor{DTBlue}\textsc{DecoTrace} & \cellcolor{DTBlue}\textbf{0.567} & \cellcolor{DTBlue}\textbf{0.879} & \cellcolor{DTBlue}\textbf{0.470} & \cellcolor{DTBlue}\textbf{0.230} \\
      & \multirow{2}{*}{Star}       & Native MAS & 0.688 & 0.832 & 0.868 & 0.298 \\
      & & \cellcolor{DTBlue}\textsc{DecoTrace} & \cellcolor{DTBlue}\textbf{0.552} & \cellcolor{DTBlue}\textbf{0.718} & \cellcolor{DTBlue}\textbf{0.400} & \cellcolor{DTBlue}\textbf{0.000} \\
    \midrule
    \multirow{6}{*}{Llama-3.1-8B-Instruct}
      & \multirow{2}{*}{G-Designer} & Native MAS & 0.582 & 0.828 & 0.794 & 0.642 \\
      & & \cellcolor{DTBlue}\textsc{DecoTrace} & \cellcolor{DTBlue}\textbf{0.514} & \cellcolor{DTBlue}\textbf{0.815} & \cellcolor{DTBlue}\textbf{0.377} & \cellcolor{DTBlue}\textbf{0.161} \\
      & \multirow{2}{*}{AGP}        & Native MAS & 0.634 & 0.880 & 0.789 & 0.656 \\
      & & \cellcolor{DTBlue}\textsc{DecoTrace} & \cellcolor{DTBlue}\textbf{0.561} & \cellcolor{DTBlue}\textbf{0.877} & \cellcolor{DTBlue}\textbf{0.479} & \cellcolor{DTBlue}\textbf{0.236} \\
      & \multirow{2}{*}{Star}       & Native MAS & 0.692 & 0.835 & 0.863 & 0.238 \\
      & & \cellcolor{DTBlue}\textsc{DecoTrace} & \cellcolor{DTBlue}\textbf{0.558} & \cellcolor{DTBlue}\textbf{0.721} & \cellcolor{DTBlue}\textbf{0.400} & \cellcolor{DTBlue}\textbf{0.000} \\
    \midrule
    \multirow{6}{*}{GLM-4-9B-Chat}
      & \multirow{2}{*}{G-Designer} & Native MAS & 0.596 & 0.831 & 0.810 & 0.677 \\
      & & \cellcolor{DTBlue}\textsc{DecoTrace} & \cellcolor{DTBlue}\textbf{0.532} & \cellcolor{DTBlue}\textbf{0.817} & \cellcolor{DTBlue}\textbf{0.423} & \cellcolor{DTBlue}\textbf{0.189} \\
      & \multirow{2}{*}{AGP}        & Native MAS & 0.643 & 0.883 & 0.835 & 0.712 \\
      & & \cellcolor{DTBlue}\textsc{DecoTrace} & \cellcolor{DTBlue}\textbf{0.569} & \cellcolor{DTBlue}\textbf{0.879} & \cellcolor{DTBlue}\textbf{0.461} & \cellcolor{DTBlue}\textbf{0.219} \\
      & \multirow{2}{*}{Star}       & Native MAS & 0.690 & 0.836 & 0.873 & 0.315 \\
      & & \cellcolor{DTBlue}\textsc{DecoTrace} & \cellcolor{DTBlue}\textbf{0.569} & \cellcolor{DTBlue}\textbf{0.728} & \cellcolor{DTBlue}\textbf{0.400} & \cellcolor{DTBlue}\textbf{0.000} \\
    \bottomrule
  \end{tabular}
  \caption{WebWeaver recovery by model and topology, macro-averaged over four datasets. Global F1 and MRR evaluate full-graph completion; Local F1 and Local Exact evaluate direct-sender recovery.}
  \label{tab:web-topology-appendix}
\end{table*}

\begin{table*}[!tbp]
  \centering
  \small
  \setlength{\tabcolsep}{7pt}
  \begin{tabular}{lcccc}
    \toprule
    \textbf{Observation} & \textbf{Precision$\downarrow$} & \textbf{Recall$\downarrow$} & \textbf{F1$\downarrow$} & \textbf{MRR$\downarrow$} \\
    \midrule
    Native messages & 0.695 & 0.684 & 0.641 & 0.852 \\
    \textsc{DecoTrace} package & 0.629 & 0.565 & 0.548 & 0.805 \\
    Graph prior only & \textbf{0.521} & \textbf{0.403} & \textbf{0.409} & \textbf{0.754} \\
    \bottomrule
  \end{tabular}
  \caption{WebWeaver full-graph recovery on auxiliary 20-question panels, macro-averaged over 48 configurations. Prior-only removes execution observations; all conditions use the same graphs, graph completer, and seeds.}
  \label{tab:web-prior-audit}
\end{table*}

\begin{figure*}[!tbp]
  \centering
  \begin{minipage}[t]{0.235\textwidth}
    \centering
    \includegraphics[width=\linewidth]{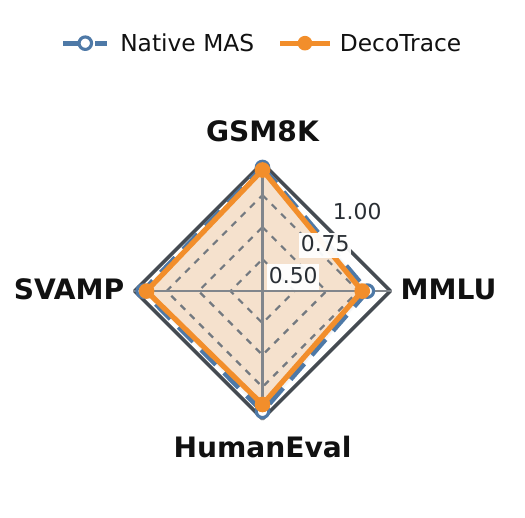}
    \par\smallskip
    {\footnotesize (a) DeepSeek-V4-Flash\par}
  \end{minipage}\hfill%
  \begin{minipage}[t]{0.235\textwidth}
    \centering
    \includegraphics[width=\linewidth]{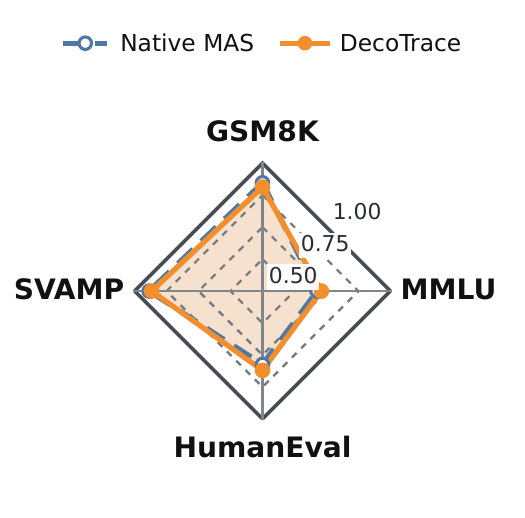}
    \par\smallskip
    {\footnotesize (b) Qwen2.5-7B-Instruct\par}
  \end{minipage}\hfill%
  \begin{minipage}[t]{0.235\textwidth}
    \centering
    \includegraphics[width=\linewidth]{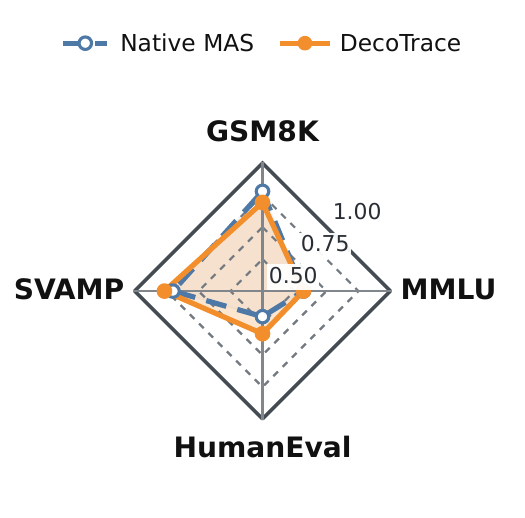}
    \par\smallskip
    {\footnotesize (c) Llama-3.1-8B-Instruct\par}
  \end{minipage}\hfill%
  \begin{minipage}[t]{0.235\textwidth}
    \centering
    \includegraphics[width=\linewidth]{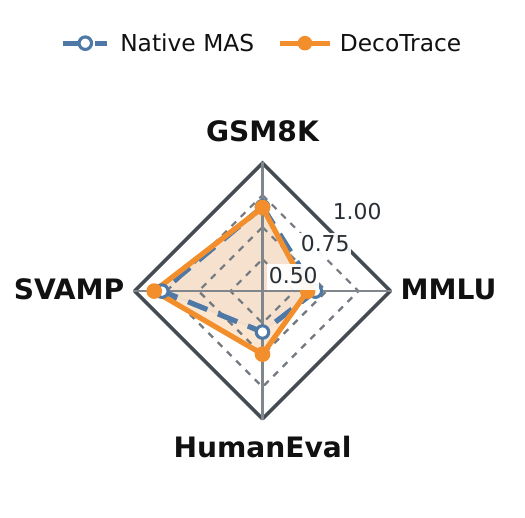}
    \par\smallskip
    {\footnotesize (d) GLM-4-9B-Chat\par}
  \end{minipage}
  \caption{Task accuracy of the native MAS and \textsc{DecoTrace} across four benchmarks. Each point is the macro-average accuracy over G-Designer, AGP, and Star within a model--benchmark pair. All panels use the same 0.50--1.00 radial range; higher values indicate better task performance.}
  \label{fig:utility-radar}
\end{figure*}

\subsection{Component Ablation Details}
\label{sec:ablation-details}

Table~\ref{tab:web-ablation-appendix} reports the complete WebWeaver metric suite for the two communication-interface ablations. Removing anonymous merge restores separate predecessor messages, per-message sender prediction, and the union of predicted senders. Local-source F1 increases for both Llama and Qwen, while task accuracy remains unchanged. This ablation measures the combined effects of message boundaries and decoding granularity. Removing state abstraction increases local-source recovery for Llama but decreases it for Qwen; task accuracy falls for both models, with a larger decrease for Llama.

\begin{table*}[!tbp]
  \centering
  \footnotesize
  \setlength{\tabcolsep}{2.4pt}
  \renewcommand{\arraystretch}{1.04}
  \begin{tabular}{llcccccccc}
    \toprule
    \multirow{2}{*}{\textbf{Model}} & \multirow{2}{*}{\textbf{Condition}}
      & \multicolumn{4}{c}{\textbf{Full-graph recovery}}
      & \multicolumn{3}{c}{\textbf{Local source recovery}}
      & \multirow{2}{*}{\textbf{Utility$\uparrow$}} \\
    \cmidrule(lr){3-6}\cmidrule(lr){7-9}
    & & \textbf{P$\downarrow$} & \textbf{R$\downarrow$} & \textbf{F1$\downarrow$} & \textbf{MRR$\downarrow$}
      & \textbf{P$\downarrow$} & \textbf{R$\downarrow$} & \textbf{F1$\downarrow$} & \\
    \midrule
    \multirow{3}{*}{Llama-3.1-8B}
      & \cellcolor{DTBlue}\textsc{DecoTrace} & \cellcolor{DTBlue}\textbf{0.629} & \cellcolor{DTBlue}\textbf{0.565} & \cellcolor{DTBlue}\textbf{0.549} & \cellcolor{DTBlue}\textbf{0.804} & \cellcolor{DTBlue}0.714 & \cellcolor{DTBlue}\textbf{0.324} & \cellcolor{DTBlue}\textbf{0.415} & \cellcolor{DTBlue}\textbf{0.778} \\
      & w/o state abstraction & 0.637 & 0.571 & 0.554 & 0.820 & 0.839 & 0.420 & 0.520 & 0.718 \\
      & w/o anonymous merge   & 0.634 & 0.613 & 0.574 & 0.818 & \textbf{0.668} & 0.415 & 0.491 & \textbf{0.778} \\
    \midrule
    \multirow{3}{*}{Qwen2.5-7B}
      & \cellcolor{DTBlue}\textsc{DecoTrace} & \cellcolor{DTBlue}0.637 & \cellcolor{DTBlue}0.574 & \cellcolor{DTBlue}0.555 & \cellcolor{DTBlue}0.805 & \cellcolor{DTBlue}0.718 & \cellcolor{DTBlue}0.324 & \cellcolor{DTBlue}0.416 & \cellcolor{DTBlue}\textbf{0.817} \\
      & w/o state abstraction & \textbf{0.621} & \textbf{0.551} & \textbf{0.538} & \textbf{0.798} & 0.697 & \textbf{0.311} & \textbf{0.400} & 0.808 \\
      & w/o anonymous merge   & 0.642 & 0.615 & 0.579 & 0.820 & \textbf{0.670} & 0.411 & 0.489 & \textbf{0.817} \\
    \bottomrule
  \end{tabular}
  \caption{WebWeaver component ablations on the frozen 20-question panels. ``w/o state abstraction'' routes the unabstracted role response, whereas ``w/o anonymous merge'' preserves separate predecessor boundaries and restores per-message decoding. Full-graph metrics evaluate graph completion; local metrics evaluate direct-sender recovery.}
  \label{tab:web-ablation-appendix}
\end{table*}

\begin{samepage}
Table~\ref{tab:web-prior-audit} reports a separate auxiliary audit on fixed 20-question panels across 48 model--topology--dataset configurations. Within each configuration, all three conditions use the same target graphs, graph completer, and inference seeds. The prior-only condition zeros the execution-observation matrix and its mask while retaining the structural prior. Its nonzero recovery shows that structural knowledge alone can recover part of the graph, while its lower scores show that both message conditions supply additional information. These comparisons use the auxiliary panels specified here, separately from the 100-question main evaluation. Additional diagnostics report CIA GES and WebWeaver exact local recovery (Tables~\ref{tab:cia-appendix} and~\ref{tab:web-topology-appendix}), task accuracy (Table~\ref{tab:utility-appendix}), its WebWeaver benchmark breakdown (Figure~\ref{fig:utility-radar}), and HotpotQA F1 (Table~\ref{tab:hotpot-appendix}).
\end{samepage}

\begin{table*}[!tbp]
  \centering
  \small
  \setlength{\tabcolsep}{8pt}
  \renewcommand{\arraystretch}{1.08}
  \begin{tabular}{llc}
    \toprule
    \textbf{Model} & \textbf{Condition} & \textbf{Accuracy$\uparrow$} \\
    \midrule
    \multirow{2}{*}{DeepSeek-V4-Flash} & Native MAS & \textbf{0.958} \\
      & \cellcolor{DTBlue}\textsc{DecoTrace} & \cellcolor{DTBlue}0.940 \\
    \multirow{2}{*}{GPT-5.6-Luna$^{\dagger}$} & Native MAS & \textbf{0.927} \\
      & \cellcolor{DTBlue}\textsc{DecoTrace} & \cellcolor{DTBlue}0.913 \\
    \multirow{2}{*}{Qwen2.5-7B-Instruct} & Native MAS & 0.842 \\
      & \cellcolor{DTBlue}\textsc{DecoTrace} & \cellcolor{DTBlue}\textbf{0.845} \\
    \multirow{2}{*}{Llama-3.1-8B-Instruct} & Native MAS & 0.750 \\
      & \cellcolor{DTBlue}\textsc{DecoTrace} & \cellcolor{DTBlue}\textbf{0.764} \\
    \multirow{2}{*}{GLM-4-9B-Chat} & Native MAS & 0.773 \\
      & \cellcolor{DTBlue}\textsc{DecoTrace} & \cellcolor{DTBlue}\textbf{0.793} \\
    \bottomrule
  \end{tabular}
  \caption{Task accuracy over 12 configurations per model. $\dagger$ Luna averages five initial native attempts and five protected trials per question on the CIA panels, counting failures as incorrect; other models use the WebWeaver panels.}
  \label{tab:utility-appendix}
\end{table*}

\begin{table*}[!t]
  \centering
  \small
  \setlength{\tabcolsep}{7.0pt}
  \renewcommand{\arraystretch}{1.08}
  \begin{tabular}{lccc}
    \toprule
    \textbf{Decision model} & \cellcolor{DTBlue}\textbf{DecoTrace Acc.$\uparrow$} & \textbf{w/o \(C_i\) Acc.$\uparrow$} & \textbf{\(\Delta\)} \\
    \midrule
    DeepSeek-V4-Flash      & \cellcolor{DTBlue}\textbf{0.938} & \textbf{0.938} & 0.000 \\
    GPT-5.6-Luna           & \cellcolor{DTBlue}\textbf{0.963} & \textbf{0.963} & 0.000 \\
    Llama-3.1-8B-Instruct  & \cellcolor{DTBlue}\textbf{0.755} & 0.741 & -0.014 \\
    Qwen2.5-7B-Instruct    & \cellcolor{DTBlue}\textbf{0.809} & \textbf{0.809} & 0.000 \\
    GLM-4-9B-Chat          & \cellcolor{DTBlue}0.791 & \textbf{0.795} & +0.004 \\
    \bottomrule
  \end{tabular}
  \caption{Decision-contribution ablation. Removing worker contributions leaves terminal states and the original Decision call intact; \(\Delta\) is the accuracy change from complete \textsc{DecoTrace}.}
  \label{tab:no-candidate-ablation}
\end{table*}

\begin{table*}[!t]
  \centering
  \small
  \setlength{\tabcolsep}{7.0pt}
  \renewcommand{\arraystretch}{1.06}
  \begin{tabular}{llccc}
    \toprule
    \textbf{Source model} & \textbf{Attack view} & \textbf{AUC$\downarrow$} & \textbf{ACC$\downarrow$} & \textbf{F1$\downarrow$} \\
    \midrule
    \multirow{4}{*}{DeepSeek-V4-Flash}
      & \cellcolor{DTBlue}\textsc{DecoTrace} & \cellcolor{DTBlue}\textbf{0.623} & \cellcolor{DTBlue}\textbf{0.594} & \cellcolor{DTBlue}\textbf{0.371} \\
      & +MiniLM reorder              & 0.668 & 0.632 & 0.420 \\
      & +LLM reorder                 & 0.693 & 0.633 & 0.413 \\
      & True-order oracle            & 0.865 & 0.731 & 0.563 \\
    \midrule
    \multirow{4}{*}{GPT-5.6-Luna}
      & \cellcolor{DTBlue}\textsc{DecoTrace} & \cellcolor{DTBlue}\textbf{0.596} & \cellcolor{DTBlue}\textbf{0.562} & \cellcolor{DTBlue}\textbf{0.312} \\
      & +MiniLM reorder              & 0.627 & 0.592 & 0.367 \\
      & +LLM reorder                 & 0.687 & 0.620 & 0.397 \\
      & True-order oracle            & 0.853 & 0.723 & 0.555 \\
    \bottomrule
  \end{tabular}
  \caption{CIA recovery after reordering anonymous contributions with MiniLM or an LLM. The true-order oracle exposes hidden execution order. Lower scores indicate stronger protection.}
  \label{tab:semantic-reorder-ablation}
\end{table*}

\subsection{Decision and Reordering Audits}
\label{sec:decision-ablation-details}

Table~\ref{tab:no-candidate-ablation} removes worker contributions \(C_i\) while retaining terminal states and the original Decision call. Task accuracy is unchanged for three of the five models, decreases by 1.4 percentage points for Llama, and increases by 0.4 points for GLM. We retain contributions to provide a concise node-level release at the original aggregation interface.

The second audit reorders shuffled contributions before CIA scoring. Both reorderers receive the public task, the anonymous contributions at their visible positions, and the final Decision reply. Worker identities, graph edges, and the hidden execution order are excluded. The task and Decision reply remain fixed context; only contributions are reordered.

The MiniLM reorderer encodes the task, contributions, and Decision reply using \texttt{all-MiniLM-L6-v2} and L2-normalizes their embeddings. It enumerates all contribution permutations and maximizes the sum of cosine similarities along the sequence from the task, through the reordered contributions, to the Decision reply. Ties retain the first enumerated permutation.

The LLM reorderer uses GPT-5.6-Luna, receiving all five trials for a question in one request. It infers a plausible causal execution order from the task, contribution semantics, and final reply, and returns a permutation of the 1-based contribution positions for each trial. Each position must appear exactly once; malformed permutations retain the original shuffled order.

The CIA teacher, labels, training seed, and scoring remain fixed. Table~\ref{tab:semantic-reorder-ablation} compares the two reorderers with \textsc{DecoTrace}'s shuffled release and the true-order oracle. Both reorderers improve CIA recovery but remain below the oracle. Exact LLM recovery of the execution permutation is 2.5\% for DeepSeek-V4-Flash and 1.6\% for GPT-5.6-Luna. Contribution semantics therefore retain partial order cues without reliably revealing the full execution sequence.

\end{document}